\documentclass[conference,a4paper]{IEEEtran}
\IEEEoverridecommandlockouts

\usepackage{cite}
\usepackage{amsmath,amssymb}
\usepackage{graphicx}
\usepackage{booktabs}
\usepackage{url}
\usepackage[hidelinks]{hyperref}
\usepackage{newtxtext}

\begin{document}

\title{Prototype Quantisation for On-Device\\
Open-Vocabulary Recognition:\\
Protocols, Pitfalls, and Catalogue Capacity}

\author{
\IEEEauthorblockN{Bibin Wilson}
\IEEEauthorblockA{\textit{Tata Consultancy Services} \\
bibin.wilson@tcs.com}
\and
\IEEEauthorblockN{Ajith Jacob}
\IEEEauthorblockA{\textit{Tata Consultancy Services} \\
ajith.jacob@tcs.com}
}

\maketitle

\begin{abstract}
Edge vision programmes increasingly need to recognise a catalogue that changes
after the device ships - new SKUs in retail, new part numbers on a manufacturing
line, new asset classes in logistics. With a conventionally supervised classifier
every such change triggers data collection, retraining, revalidation and a
fleet-wide firmware reflash, a recurring cost that weighs heavily on total cost of
ownership. Open-vocabulary models remove that cycle: they store one embedding
vector, a \emph{prototype}, per recognisable class, so adding a class means writing
a vector rather than retraining a network. On microcontroller-class hardware the
binding constraint then moves from the network to that table - the prototype table,
not the model, decides how large a catalogue a device can serve. This paper presents
a systematic study of how that table should be stored for a sub-1\,MB
open-vocabulary model. We show that the storage protocol in common use leaves
substantial capacity unclaimed, and that a change in quantisation granularity - one
scale per embedding coordinate rather than one per class - makes 4-bit prototypes
statistically indistinguishable from full precision and 2-bit prototypes viable at
approximately one accuracy point. For a representative 512\,KB prototype budget this
raises the deployable catalogue from $2{,}048$ to $8{,}192$ classes on unchanged
hardware. Because the change concerns how the table is written rather than how the
model is trained, it requires no retraining, no revalidation and no new hardware,
and can be adopted by devices already in the field. We trace the effect to a single
high-energy coordinate of the CLIP text embedding interacting with Matryoshka prefix
truncation, confirm the mechanism across three teacher encoders, and validate all
headline results against three independently pretrained models. We report the
conditions under which the trade-off fails, together with two low-cost evaluation
checks.
\end{abstract}


\section{Introduction}
\label{sec:intro}

A recurring requirement in industrial edge vision is recognition against a catalogue
that changes after the device ships. A conventionally
supervised classifier fixes its label set at training time, so every catalogue change
triggers a cycle of data collection, retraining, revalidation and firmware reflash
across a fleet - a recurring cost that weighs heavily on total cost of ownership
and, in our experience, is a common reason edge-vision systems struggle to scale
beyond pilots.

Open-vocabulary vision--language models offer a structurally different maintenance
model. In a decoupled deployment, only the image encoder runs on the device; its
output is compared against a stored table of class \emph{prototypes} - text
embeddings computed offline by a large teacher~\cite{clip}. Adding a class then
means computing one vector and writing it to the device: no retraining, no
revalidation, no reflash. This property is the principal motivation for sub-1\,MB
open-vocabulary models~\cite{tinyvlm}.

The maintenance model, however, relocates the binding resource constraint. The network
is a fixed cost - 826\,KB of flash in the system studied here - while the prototype
table grows with the catalogue, at $K \times d \times b/8$ bytes for $K$ classes at
$d$ dimensions and $b$ bits per weight. At $K{=}80$ the table is negligible; at
$K{=}5{,}000$, a realistic retail catalogue, it reaches 1.25\,MB at 8-bit precision
and no longer fits alongside the model on a 2\,MB part. The deployable vocabulary
of such a system is therefore decided by how its prototype table is quantised.

This paper presents a systematic study of that question for a representative
sub-1\,MB system. The study matters commercially as well as technically: at the
capacities involved, the choice of storage protocol is the difference between a
catalogue of two thousand classes and one of eight thousand on identical hardware,
and because the findings concern how the table is \emph{written} rather than how the
model is trained, they can be adopted by an existing fleet at effectively zero
engineering cost. Our contributions are:

\begin{enumerate}
\item \textbf{A pitfall, root-caused.} The natural protocol - per-row scales
      without re-normalisation - produces an apparent $16.4\%$ relative loss at
      4-bit storage that is an evaluation artefact, not a property of the
      arithmetic. The one-line remedy is worth $+4.03 \pm 0.50$ top-1 points on
      COCO, with a consistent effect direction across three pretrained models on all
      five benchmarks (Sections~\ref{sec:defect} and~\ref{sec:results}).
\item \textbf{A mechanism, causally supported.} The norm drift is traced to a single
      coordinate of the CLIP text embedding carrying 24$\times$ the median coordinate
      energy, whose position interacts with Matryoshka prefix truncation. A
      three-teacher natural experiment shows the pathology follows the coordinate's
      position, not the encoder (Section~\ref{sec:defect}).
\item \textbf{A recommended storage protocol and its limits.} With per-coordinate
      quantisation scales, 4-bit prototypes match float32 and 2-bit prototypes cost
      approximately one point, quadrupling class capacity per unit flash with no
      retraining and no hardware change. The dimension-versus-precision allocation
      at fixed budget, by contrast, is shown to be unstable across pretraining seeds
      on two of five benchmarks (Section~\ref{sec:results}).
\item \textbf{Evaluation practice.} Two low-cost checks: a unit-norm assertion
      that detects the artefact class analysed here, and a prediction-concentration
      statistic with a majority-class baseline that identifies benchmarks on which
      absolute accuracy is uninterpretable (Section~\ref{sec:discussion}).
\end{enumerate}

\section{Related Work}
\label{sec:related}

\textbf{Open-vocabulary recognition on constrained hardware.} Contrastive
vision--language pretraining~\cite{clip} established zero-shot recognition by
comparing image embeddings against text embeddings of class names; the base model
studied here~\cite{tinyvlm} distils a CLIP ViT-B/32 teacher into a sub-1\,MB student
and stores class prototypes as quantised integer vectors. Sub-megabyte vision
stacks~\cite{mcunet,tflite_micro} routinely deploy INT8 networks, but the
quantisation of \emph{embedding tables} used for similarity search has received less
scrutiny than that of network weights.

\textbf{Matryoshka representations.} Matryoshka representation
learning~\cite{matryoshka} trains embeddings whose every prefix is itself usable, so
one model serves multiple dimensions by truncation; the principle extends to network
architecture~\cite{matformer} and integer bit-widths~\cite{nair2025matquant}. The
interaction between prefix truncation and quantisation error - central to the
mechanism identified here - has, to our knowledge, not been examined previously.

\textbf{Outlier coordinates and quantisation.} The natural-language literature
documents \emph{rogue dimensions}: a few coordinates whose magnitude dominates
similarity computations~\cite{timkey2021rogue}. In large-model quantisation the
standard remedy is an incoherence-inducing rotation~\cite{ashkboos2024quarot,
liu2025spinquant}. Section~\ref{sec:defect} shows a rogue dimension is the mechanism
behind the pitfall analysed here; Section~\ref{sec:discussion} shows the rotation
remedy, constrained to respect Matryoshka nesting, is dominated by a simpler change
of quantisation granularity.

\section{System Under Study and Methodology}
\label{sec:setup}

\subsection{Base model and prototype construction}

The system studied is a sub-1\,MB open-vocabulary recogniser for
microcontroller-class hardware~\cite{tinyvlm}: a MobileNetV2 backbone at width
multiplier $0.35$, distilled from a CLIP ViT-B/32 teacher, producing a
256-dimensional embedding trained with a Matryoshka objective over the prefix set
$\{16, 32, 64, 128, 256\}$; the INT8 encoder occupies 826\,KB of flash. Prototypes
are computed offline with the teacher's text encoder: each class name is embedded
under four prompt templates, averaged, L2-normalised, truncated to the target
dimension $d$ and re-normalised. At inference the device computes
$\hat{c} = \arg\max_c \langle z, p_c \rangle$ with $z$ the L2-normalised image
embedding and $p_c$ the stored prototype of class $c$.

\subsection{Quantisation protocols compared}

Three protocols for storing and scoring the prototype table are compared throughout.
\emph{Naive (per-row)}: asymmetric min--max integer quantisation with one scale and
zero-point per prototype row (per class), the dequantised vectors used directly in
the $\arg\max$ without re-normalisation - the natural first implementation and the
baseline throughout. \emph{Re-normalised}: identical storage, with each dequantised
prototype re-normalised to unit length before scoring. \emph{Per-coordinate}: one
scale and zero-point per embedding coordinate (column) rather than per class, with
re-normalisation. Bit-widths $b \in \{8, 4, 2\}$ are evaluated against a float32
reference at the Matryoshka prefixes $d \in \{64, 128, 256\}$; headline comparisons
use $d{=}256$.

\subsection{Datasets, models, and statistical methodology}

Evaluation uses the base model's five zero-shot classification benchmarks: COCO (80
classes; 4{,}952 validation images), LVIS (1{,}203; 10{,}000), Flowers102 (102;
6{,}149), Food101 (101; 10{,}000) and Core50 (10; 10{,}000). The metric throughout is
zero-shot top-1 accuracy.

To separate properties of the method from properties of a single training run, all
headline comparisons are repeated against three student models pretrained from
independent random seeds (42, 123, 456) under an otherwise identical recipe. Paired
differences on identical images are tested with McNemar's exact test; interval
estimates are 95\% percentile bootstrap confidence intervals over images (10{,}000
resamples). For cross-seed aggregates we report mean $\pm$ population standard
deviation and, because three runs cannot support a meaningful variance estimate
alone, we additionally report \emph{sign stability}: whether all three seeds agree in
the direction of an effect.

All experiments are post-training analyses of existing checkpoints; no model was
retrained for this work. As an implementation check, our pipeline reproduces the
output of the base model's reference evaluation code cell for cell across the
$\{64,128,256\}{\times}\{\text{FP32},\text{INT8},\text{INT4}\}$ grid, so all
comparisons are like-for-like, and an independent rerun of the full five-dataset
grid on different hardware agrees to within $0.17$ points on all 60 cells.

\section{A Quantisation Pitfall and Its Root Cause}
\label{sec:defect}

\subsection{Norm drift under per-row quantisation}

The naive protocol scores $\arg\max_c \langle z, \tilde{p}_c \rangle$ with
$\tilde{p}_c$ the \emph{dequantised but not re-normalised} prototype. Per-row
asymmetric quantisation inflates each prototype's norm by a different amount, and an
$\arg\max$ over unnormalised inner products converts that inflation into a per-class
bias: a class whose prototype norm grew by 7\% wins comparisons it should lose.
Table~\ref{tab:drift} quantifies the drift and the dynamic range that drives it.

\begin{table}[t]
\caption{L2 norm of quantised prototypes (exactly $1.0$ before quantisation), and the
per-row dynamic range that sets the quantisation step.}
\label{tab:drift}
\centering
\begin{tabular}{lccc}
\toprule
\textbf{Dim} & \textbf{INT8 mean / spread} & \textbf{INT4 mean / spread} & \textbf{range/rms} \\
\midrule
64  & 1.0001 / 0.0029 & 1.0057 / 0.0556 & 5.36 \\
128 & 0.9999 / 0.0029 & 1.0093 / 0.0671 & 7.17 \\
256 & 1.0002 / 0.0031 & \textbf{1.0420 / 0.0704} & \textbf{15.81} \\
\bottomrule
\end{tabular}
\end{table}

Re-normalising before the $\arg\max$ moves COCO $256$d/INT4 accuracy from $23.20$ to
$27.44$ against a float32 reference of $27.75$: a paired gain of $+4.24$ points on
this model (95\% CI $[+3.49,+4.99]$, $p{=}1.4\mathrm{e}{-}28$ over $4{,}952$ images).
What the naive protocol presents as a $-16.4\%$ relative cost of 4-bit storage is
thus $-1.1\%$.

\subsection{A rogue coordinate interacting with prefix truncation}

\begin{figure}[t]
\centerline{\includegraphics[width=0.92\columnwidth]{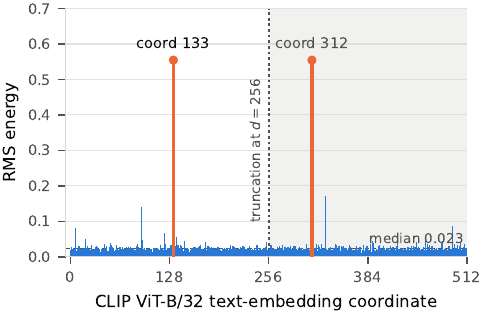}}
\vspace{-6pt}
\caption{Per-coordinate RMS energy of the CLIP ViT-B/32 text prototypes over the 80
COCO classes. Coordinate 133 carries 24$\times$ the median coordinate energy and
lies \emph{below} the $d{=}256$ truncation point; its equally large twin at 312 lies
beyond every Matryoshka prefix (shaded) and never enters the similarity
computation.}
\label{fig:spectrum}
\vspace{-6pt}
\end{figure}

The drift originates in a single coordinate. Coordinate 133 of the CLIP ViT-B/32
text embedding carries 24$\times$ the median coordinate energy (RMS $0.5547$ against
a median of $0.0231$) and lies in the $[128,256)$ band: absent from the 16- to
128-dimensional prefixes, present only at 256 (Fig.~\ref{fig:spectrum}). Because
per-row quantisation derives its step from each row's min--max range, this one
coordinate sets the step for all others: range-to-RMS rises from $3.99$ at $d{=}16$
to $15.81$ at $d{=}256$, where the INT4 step reaches $1.054\times$ the typical
coordinate magnitude - the step exceeds the signal, and ordinary coordinates are
rounded to noise.

This is an instance of the rogue-dimension phenomenon~\cite{timkey2021rogue}. The
observation added here is its interaction with \emph{prefix truncation}: because
rogue coordinates sit at fixed indices, quantisability is non-monotone in prefix
length - how well a Matryoshka prefix quantises depends on which rogue coordinates
the truncation point happens to include.

\subsection{A three-teacher natural experiment}

If the mechanism is correct, the pathology should follow the coordinate's
\emph{position} rather than the model. Table~\ref{tab:teachers} repeats the analysis
with three CLIP text encoders on identical prompts. Every encoder exhibits a dominant
rogue coordinate; the dynamic range at $d{=}256$ is pathological if and only if that
coordinate falls inside the prefix. ViT-B/16 acts as a negative control from the same
architecture family, and incidentally explains how easily the pitfall can escape
notice: an evaluation built on that encoder would never surface it.

\begin{table}[t]
\caption{The pathology follows the rogue coordinate's position, not the encoder. Same
prompts, same protocol, three teachers.}
\label{tab:teachers}
\centering
\begin{tabular}{lccccc}
\toprule
\textbf{Teacher} & \textbf{Rogue coord.} & \textbf{Energy} & \textbf{In prefix?} & \textbf{range/rms} \\
\midrule
ViT-B/32 & 133 & 24.0$\times$ & \textbf{yes} & \textbf{15.81} \\
ViT-B/16 & 362 & 32.7$\times$ & no          & 8.79 \\
RN50     & 222 & 45.3$\times$ & \textbf{yes} & \textbf{16.32} \\
\bottomrule
\end{tabular}
\end{table}

\section{Results}
\label{sec:results}

\subsection{Effect of re-normalisation across datasets and seeds}

Table~\ref{tab:generalize} applies the re-normalisation remedy on all five
benchmarks against all three pretrained models. The effect direction is identical
across seeds on every dataset: a gain on four, a small consistent loss on the fifth
(Flowers102). Where the effect is small (LVIS, Flowers102) individual seeds do not
always reach significance, but the direction never reverses; on COCO, Food101 and
Core50 every seed is independently significant at $p<10^{-5}$.

\begin{table}[t]
\caption{Effect of re-normalisation at 256d/INT4 across three pretrained models
(seeds 42/123/456); $\Delta$ is paired accuracy after minus before.}
\label{tab:generalize}
\centering
\begin{tabular}{lrrrr}
\toprule
\textbf{Dataset} & \textbf{$\Delta_{42}$} & \textbf{$\Delta_{123}$} & \textbf{$\Delta_{456}$} & \textbf{mean $\pm$ std} \\
\midrule
COCO       & $+4.24$ & $+3.35$ & $+4.51$ & $\mathbf{+4.03 \pm 0.50}$ \\
Core50     & $+1.78$ & $+2.84$ & $+1.65$ & $\mathbf{+2.09 \pm 0.53}$ \\
Food101    & $+0.60$ & $+0.64$ & $+0.81$ & $\mathbf{+0.68 \pm 0.09}$ \\
LVIS       & $+0.29$ & $+0.19$ & $+0.05$ & $+0.18 \pm 0.10$ \\
Flowers102 & $-0.21$ & $-0.05$ & $-0.34$ & $-0.20 \pm 0.12$ \\
\bottomrule
\end{tabular}
\end{table}

\subsection{Precision sweep under the remedied protocols}

\begin{figure}[t]
\centerline{\includegraphics[width=0.92\columnwidth]{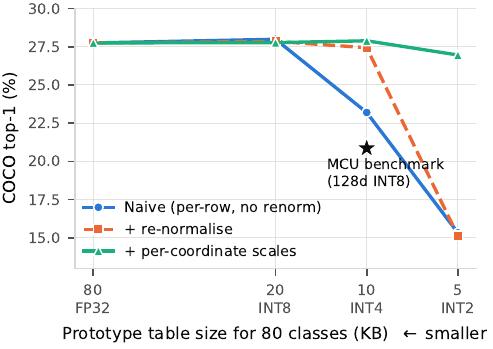}}
\vspace{-6pt}
\caption{COCO top-1 against prototype-table size at $d{=}256$ as precision is
swept. The naive protocol collapses below INT8; re-normalising recovers INT4;
per-coordinate scales hold to INT2. The star marks the base model's MCU benchmark
configuration (128d/INT8).}
\label{fig:pareto}
\vspace{-6pt}
\end{figure}

Replacing per-row (per-class) scales with per-coordinate (per-dimension) scales
removes the coupling identified in Section~\ref{sec:defect}: a rogue coordinate then
receives its own scale and no longer sets the step for every other coordinate.
Table~\ref{tab:protocol} isolates the two changes.

\begin{table}[t]
\caption{COCO top-1 (\%) at 256 dimensions under the three protocols. Each row
changes one element relative to the row above. Bytes are per class.}
\label{tab:protocol}
\centering
\begin{tabular}{lccccc}
\toprule
\textbf{Protocol} & \textbf{FP32} & \textbf{INT8} & \textbf{INT4} & \textbf{INT2} \\
& \emph{1024\,B} & \emph{256\,B} & \emph{128\,B} & \emph{64\,B} \\
\midrule
Naive (per-row, no renorm)        & 27.75 & 27.99 & 23.20 & 15.33 \\
$+$ re-normalise                  & 27.75 & 27.85 & 27.44 & 15.13 \\
$+$ per-coordinate scales         & 27.75 & 27.77 & \textbf{27.89} & \textbf{26.96} \\
\bottomrule
\end{tabular}
\end{table}

Under the remedied protocol, INT4 is statistically indistinguishable from float32 on
the seed-42 model ($+0.14$, CI $[-0.18,+0.46]$, $p{=}0.46$); across the three
pretrained models the effect remains small and does not hold a consistent sign on
LVIS ($+0.07/+0.19/-0.02$), the expected behaviour of a true null. INT2 halves the
table again at a cost that, unlike the INT4 step, is sign-stable across all three
models: $-1.14 \pm 0.25$ points against INT8 on COCO and $-0.64 \pm 0.09$ on LVIS.
The cost is small but real; a protocol that reports INT2 as lossless is measuring
its own noise floor. Section~\ref{sec:discussion} translates these steps into
catalogue capacity.

\subsection{Dimension versus precision at fixed budget}

At a fixed byte budget the table can buy embedding dimensions or precision.
Table~\ref{tab:iso} compares two configurations of identical cost (128\,B per
class) across the three pretrained models. On COCO, LVIS and Food101 the
outcome is sign-stable across seeds - dimensions win decisively on the first two,
precision narrowly and consistently on the third. On Flowers102 and Core50 \emph{the
sign itself is not stable}: Core50 ranges from $-4.66$ to $+1.84$ across three
otherwise-identical pretraining runs. A single-run evaluation of this allocation
can therefore return the wrong sign with high apparent confidence: an earlier stage
of this study observed Core50's $-4.66$ at $p{=}9.2\mathrm{e}{-}23$ before the
cross-seed analysis revealed the instability.

\begin{table}[t]
\caption{Identical 128\,B per class: 128d/INT8 versus 256d/INT4 per-coordinate,
across three pretrained models. \emph{Stable}: all three seeds agree in direction.}
\label{tab:iso}
\centering
\begin{tabular}{lrrrrc}
\toprule
\textbf{Dataset} & \textbf{$\Delta_{42}$} & \textbf{$\Delta_{123}$} & \textbf{$\Delta_{456}$} & \textbf{mean $\pm$ std} & \textbf{stable?} \\
\midrule
COCO       & $+7.03$ & $+5.94$ & $+7.53$ & $\mathbf{+6.83 \pm 0.66}$ & yes \\
LVIS       & $+1.00$ & $+0.89$ & $+0.93$ & $\mathbf{+0.94 \pm 0.05}$ & yes \\
Food101    & $-0.12$ & $-0.23$ & $-0.03$ & $-0.13 \pm 0.08$ & yes \\
Flowers102 & $-0.28$ & $+0.60$ & $-0.57$ & $-0.08 \pm 0.50$ & \textbf{no} \\
Core50     & $-4.66$ & $-3.45$ & $+1.84$ & $-2.09 \pm 2.82$ & \textbf{no} \\
\bottomrule
\end{tabular}
\end{table}

A partial mechanistic account was investigated: the base model attributes
non-monotone truncation accuracy on low-coverage datasets to the CLIP teacher's
common (mean) direction dominating cosine similarity~\cite{tinyvlm}. Removing that
direction from both sides does reverse the 128-versus-256 relationship on the
seed-42 model (128d falls from $16.53$ to $11.65$; 256d rises from $12.13$ to
$13.08$), consistent with the mechanism, but it neither yields a monotone curve nor
survives a control: the same centering renders COCO's previously monotone curve
non-monotone. Anisotropy is therefore a plausible contributor rather than a
validated explanation, and the allocation decision should be validated per
deployment across more than one training run.

\section{Discussion}
\label{sec:discussion}

\subsection{Deployment implications}

Table~\ref{tab:impact} translates the recommended protocol into catalogue capacity
for
a representative 512\,KB prototype budget. Moving from INT8 to per-coordinate INT2
quadruples the deployable catalogue - from 2{,}048 to 8{,}192 classes - for
approximately one top-1 point, with no retraining and no hardware change; INT4
doubles it at a cost indistinguishable from zero. The impact profile is what makes
these findings operationally significant: adoption is a storage-format change with
no retraining, no revalidation and no new hardware, so it can be rolled out to
devices already in the field; the benefit is immediate and permanent; and because
the remedy and the per-coordinate protocol are properties of CLIP-family text
embeddings and of per-row-quantised tables - not of one model - they replicate
across every domain where the decoupled architecture is used, from retail shelf
intelligence and manufacturing part identification to logistics asset tracking and
field-service equipment recognition. The larger the catalogue a programme requires,
the larger the saving becomes.

\begin{table}[t]
\caption{Catalogue capacity of a 512\,KB prototype budget under the recommended
protocol. COCO top-1 at 256d. (Naive protocol: INT8 27.99, INT4 23.20.)}
\label{tab:impact}
\centering
\begin{tabular}{lrrr}
\toprule
\textbf{Configuration} & \textbf{B/class} & \textbf{Classes} & \textbf{Top-1} \\
\midrule
FP32 prototypes            & 1024 & 512   & 27.75 \\
INT8 baseline              & 256  & 2{,}048 & 27.77 \\
INT4, per-coordinate       & 128  & 4{,}096 & \textbf{27.89} \\
INT2, per-coordinate       & 64   & \textbf{8{,}192} & 26.96 \\
\bottomrule
\end{tabular}
\end{table}

\subsection{Evaluation practice}

The pitfall of Section~\ref{sec:defect} is easy to miss precisely because a typical
evaluation reports a single accuracy figure per configuration and asserts nothing
about its own internals. Two low-cost checks address the two distinct failure modes
this study surfaced.

\emph{Unit-norm assertion.} Vectors entering a cosine-similarity $\arg\max$ must
have unit length, and Table~\ref{tab:drift} shows the pitfall is precisely a
violation of that invariant (mean norm $1.042$ at 256d/INT4); a two-line assertion
on the dequantised prototypes detects it immediately. Notably, the second check
would \emph{not}: under the naive protocol the concentration share was $0.099$,
\emph{lower} than the remedied protocol's $0.183$, because the norm bias spreads
wins across the inflated classes rather than concentrating them.

\emph{Prediction concentration and majority-class baseline.} The first statistic
is the share of predictions assigned to the single most-predicted class - a share
near $1$ means the classifier has degenerated onto one prototype - normalised by the
share of the most common \emph{true} class so it is comparable across label skews.
The second is the accuracy of a constant classifier answering the most common
label.

\begin{table}[t]
\caption{Prediction concentration at 256d/FP32 with the majority-class baseline.
Ratio: prediction concentration over label concentration.}
\label{tab:collapse}
\centering
\begin{tabular}{lrrrrrr}
\toprule
\textbf{Dataset} & \textbf{Cls.} & \textbf{Top-1} & \textbf{Majority} & \textbf{Collapse} & \textbf{Ratio} \\
\midrule
COCO       & 80     & 27.75 & \textbf{31.58} & 0.177 & \textbf{0.6}$\times$ \\
LVIS       & 1{,}203 & 8.85  & 1.44          & 0.074 & 5.1$\times$ \\
Core50     & 10     & 12.13 & \textbf{15.00} & 0.740 & 4.9$\times$ \\
Flowers102 & 102    & 4.77  & 3.87          & 0.406 & 10.5$\times$ \\
Food101    & 101    & 5.62  & 2.50          & 0.442 & 17.7$\times$ \\
\bottomrule
\end{tabular}
\end{table}

Table~\ref{tab:collapse} reports both statistics for this benchmark suite; both
replicate across the three pretrained models, with every verdict below unchanged.
Every dataset scores far above chance (Flowers102 at $p{=}2.5\mathrm{e}{-}104$, Food101 at
$6.8\mathrm{e}{-}230$, Core50 at $2.9\mathrm{e}{-}12$), so none can be dismissed as
carrying no signal. However, on COCO and Core50 the majority-class baseline exceeds
the model's accuracy (31.58 against 27.75; 15.00 against 12.13). By this measure
LVIS, with 1{,}203 classes and a 1.44\% baseline, is the strongest benchmark in the
suite. This observation bounds the interpretation of absolute accuracy on this
suite - for the base model's reported figures as much as for those presented here. It
does not affect the comparisons in this paper, which are paired on identical images
and labels so that the baseline cancels; but it implies that a benchmark figure alone
is not evidence of useful capability, and both statistics are cheap enough to include
in any acceptance test.

\subsection{Rotation-based remedies: a negative result}

Rogue coordinates are conventionally handled by rotation into an incoherent
basis~\cite{ashkboos2024quarot,liu2025spinquant}. Rotation, however, conflicts with
prefix truncation: preserving the validity of every Matryoshka prefix requires the
first $k$ outputs to depend only on the first $k$ inputs at each nesting point $k$,
forcing a block-lower-triangular transform, and orthogonality then forces
block-diagonality over the nesting bands. A Matryoshka embedding can therefore be
de-outliered only \emph{within} bands, never across them.

The cost of this constraint, measured on COCO at 256d/INT4 (seed 42): identity
$27.44$; prefix-preserving block-diagonal Hadamard $27.77$; unconstrained Hadamard
$28.03$ - an ordering that replicates on all three pretrained models. The nesting
constraint costs approximately $0.3$ points, and on every seed the admissible
variant is beaten by per-coordinate scales ($27.89$), which require no basis
change - reported here so the implementation effort is not duplicated elsewhere.

\section{Limitations}
\label{sec:limitations}

The norm-drift and rogue-coordinate analyses concern the teacher's prototypes and
are independent of the student; the rotation and concentration analyses were
repeated on all three pretrained models with unchanged orderings (tabulated values
are seed 42). All results use one backbone width ($0.35\times$) and concern the prototype
table only; quantisation of the 826\,KB vision encoder is out of scope. Byte counts
in Table~\ref{tab:impact} are computed from table geometry, not measured on
hardware. The Core50 instability has a plausible but unvalidated partial account
(Section~\ref{sec:results}), and absolute accuracies are subject to the
majority-class caveat of Section~\ref{sec:discussion}.

\section{Conclusion}
\label{sec:conclusion}

For an edge deployment whose value depends on a catalogue that keeps growing, the
prototype table is the resource that matters, and how it is written decides how far
the programme can scale on hardware it has already bought. The protocol recommended
here - re-normalisation with per-coordinate quantisation scales - makes 4-bit
prototypes indistinguishable from full precision and 2-bit prototypes viable at
approximately one accuracy point, quadrupling the maintainable catalogue of a fixed
flash budget. It is a change to a storage format, so adoption costs no retraining,
no revalidation and no reflash.

Two cautions carry as much practical weight as the result. Trading embedding
dimensions against precision at a fixed byte budget is worth $+6.8$ points on COCO
on average, yet ranges from $-4.7$ to $+1.8$ on Core50 across pretraining seeds
alone; that allocation should be validated per deployment rather than adopted from a
single run. And two checks belong in any acceptance test for a system of this kind:
assert the unit-norm invariant that cosine-similarity scoring depends on, and report
prediction concentration against a majority-class baseline alongside accuracy, so
that a headline number is never mistaken for evidence of capability.

\bibliographystyle{IEEEtran}
\bibliography{references}

\end{document}